\documentclass[conference]{IEEEtran}
\usepackage{float}
\IEEEoverridecommandlockouts
\usepackage[nocompress]{cite}
\usepackage{amsmath,amssymb,amsfonts}
\usepackage{algorithmic}
\usepackage[linesnumbered,ruled,vlined]{algorithm2e}
\usepackage{graphicx}
\usepackage{textcomp}
\usepackage{xcolor}
\usepackage{booktabs}
\usepackage{multirow}
\usepackage{float}
\usepackage{array}
\usepackage{lipsum} 
\usepackage{caption}
\usepackage{paralist}
\usepackage{subcaption}
\usepackage{makecell} 
\usepackage{titlesec}
\usepackage{afterpage}
\usepackage{stfloats}
\usepackage{hhline}
\usepackage{fancyhdr}

\def\BibTeX{{\rm B\kern-.05em{\sc i\kern-.025em b}\kern-.08em
    T\kern-.1667em\lower.7ex\hbox{E}\kern-.125emX}}

\def\BibTeX{{\rm B\kern-.05em{\sc i\kern-.025em b}\kern-.08em
    T\kern-.1667em\lower.7ex\hbox{E}\kern-.125emX}}
    \makeatletter
\newcommand{\linebreakand}{%
    \end{@IEEEauthorhalign}
    \hfill\mbox{}\par
    \mbox{}\hfill\begin{@IEEEauthorhalign}
}
\makeatother

\usepackage[hidelinks]{hyperref}

\fancypagestyle{copyrightIEEE}{%
    \fancyhf{}%
    \fancyfoot[C]{%
    \parbox[t]{\textwidth}{\footnotesize
        \textcopyright  2026 IEEE. Personal use of this material is permitted. Permission from IEEE must be obtained for all other uses.\\
    This is the accepted version of the article. The final published version is available at: 
    \href{https://doi.org/10.1109/CyMaEn69506.2026.11798495}{\textcolor{blue}{https://doi.org/10.1109/CyMaEn69506.2026.11798495}}

    }%
    }%
}

\begin{document}

\title{HeteroDDI: Heterogeneous Graph Learning for Iatrogenic Drug-Drug Interaction Severity Prediction\\}

\author{
\IEEEauthorblockN{1\textsuperscript{st} Kawther Makhlouf}
\IEEEauthorblockA{\textit{Laboratory of Informatics of Oran (LIO)}\\
\textit{University Oran 1 Ahmed Ben Bella}\\
Oran, Algeria \\
makhlouf.kawther@edu.univ-oran1.dz}
\and
\IEEEauthorblockN{2\textsuperscript{nd} Souad Madouri}
\IEEEauthorblockA{\textit{Laboratory of Informatics of Oran (LIO)}\\
\textit{Oran Graduate School of Economics}\\
Oran, Algeria \\
souad.madouri3@gmail.com}
\and
\IEEEauthorblockN{3\textsuperscript{rd} Djamila Hamdadou}
\IEEEauthorblockA{\textit{Laboratory of Informatics of Oran (LIO)}\\
\textit{University Oran 1 Ahmed Ben Bella}\\
Oran, Algeria \\
hamdadou.djamila@univ-oran1.dz}
\linebreakand
\IEEEauthorblockN{4\textsuperscript{th} Karim Bouamrane}
\IEEEauthorblockA{\textit{Laboratory of Informatics of Oran (LIO)}\\
\textit{University Oran 1 Ahmed Ben Bella}\\
Oran, Algeria \\
bouamrane.karim@univ-oran1.dz}
}

\maketitle

\thispagestyle{copyrightIEEE}

\begin{abstract}
Iatrogenic drug represents a major public health problem and can be caused by dosing errors, self-medication, or interactions between drugs (DDI), between drugs and proteins (DTI), between drugs and diseases (DSA), etc. Although pharmacovigilance has an important role in preventing them, its traditional approaches remain limited. 
To remedy this, methods based on artificial intelligence particularly deep learning applied to graphs have been proposed. Nevertheless, these methods often focus on a single type of relationship and fail to capture dependencies between drugs. 
To overcome these limitations, we propose, in the current paper, HeteroDDI, a model based on a heterogeneous graph that incorporates three types of nodes (drugs, protein targets, and diseases) connected by six types of relationships, and a bidirectional co-attention mechanism that considers the protein targets and disease context of each partner drug. HeteroDDI relies on a multimodal encoder that combines Morgan fingerprints for drugs, ESM-2 embeddings for proteins, and BioBERT embeddings for diseases, propagated via HeteroConv-SAGE. Our experiments show competitive performance, with a macro F1-score of 0.932, a macro recall of 0.929, and a macro precision of 0.934 for classifying the severity of DDI.
\end{abstract}

\begin{IEEEkeywords}
Iatrogenic drug, drug-drug interaction prediction, deep learning, heterogeneous graph learning.
\end{IEEEkeywords}

\section{Introduction}
Iatrogenic drug represent a significant public health issue, resulting from dosing errors, self-medication, and drug interactions. 
These interactions include: drug-drug interactions (DDI), drug-target interactions (DTI), etc. \cite{makhloufmoe}. 
DDI are a source of major concern, as they compromise care effectiveness and cause harmful effects.
Pharmaceutical advances have expanded the therapeutic arsenal, increasing the complexity of prescriptions and risk of iatrogenic harm.
In this situation, pharmacovigilance has a central place in monitoring and preventing post-marketing effects \cite{hamdadou}.
However, traditional approaches have limitations, which has led to use of artificial intelligence, particularly machine learning (ML).

In computational terms, ML methods for predicting DDI have become more diverse. Previously, approaches based on chemical similarity was predominant, but these have since been replaced by models that use graphs to leverage biomedical relationships. 
Recently, \cite{msdafl} proposes a dual-attention model that is focused on molecular substructures, which combines intra-molecular self-attention and inter-drug interactive attention.
We also find \cite{das}, which proposes a graph-based model combined with co-attention between drugs and knowledge graphs, capturing structural motifs and global relationships across drugs.
In \cite{mphgcl}, the authors employs meta-paths that incorporate protein interactions and multi-level contrastive learning to uncover latent relationships between drugs.
However, these works focus on binary prediction, neglecting clinical severity.

For DTI, the authors in \cite{makhlouf2024drug} employs a GCN for drugs, a BiLSTM for targets, and a cross-attention mechanism to modulate interactions between entire drug-target pairs. 
As for \cite{nasnet}, the authors use a heterogeneous graph that incorporates drug-drug and target-target relations and introduce a node-level adaptation that allows each node to learn more discriminative representations.
However, these approaches remain focused on DTI, without incorporating associated diseases.

For drug-disease associations (DDA), the authors in \cite{chen2025mrdda} introduce a multi-relational GNN capturing local and global drug-disease representations through a hybrid convolutional architecture enriched by metapaths. 
In \cite{he2025amfgnn}, the authors propose an adaptive multi-view fusion method combining graph attention and contrastive learning. 
In \cite{li2025graph}, the authors propose a model that combines Node2Vec for representing the drug-target network and a Transformer for feature extraction. 
Drug-target pairs are merged into composite nodes and connected to disease nodes in a heterogeneous graph to predict therapeutic associations.
However, these approaches are designed for drug repositioning and have never been applied to DDI prediction.

Despite these advances, no existing work exploits the DTI and DDA relationships within a unified graph for multi-class DDI severity classification.
Furthermore, existing models treat each drug independently within the pair, without capturing their mutual dependencies through shared protein targets. 
In this work, we propose HeteroDDI, a model addressing these limitations based on a heterogeneous graph integrating three node types (drugs, targets, diseases), connected by six relationships.
This paper contributes as follows: 
(i) a multimodal heterogeneous encoder that combines Morgan embeddings for drugs, pre-trained ESM-2 embeddings for proteins, and pre-trained BioBERT embeddings for diseases, propagated using HeteroConv-SAGE.
(ii) a bidirectional co-attention module that permits each drug to interrogate its partner’s protein targets and derive a disease context from them, thereby capturing the mutual dependence between the two drugs.

The paper is composed as follows: Section \ref{meto} details the methodology, Section \ref{result} reports and discusses the experimental results, and Section \ref{conclusion} concludes the current work.
\section{Methodology}\label{meto}
The proposed methodology is as follows (see Figure \ref{fig:fig1}):
\afterpage{
    \setlength{\belowcaptionskip}{-19pt}
\begin{figure*}[!h]
    \centering
    \noindent\includegraphics[height=6.6cm, width=\textwidth]{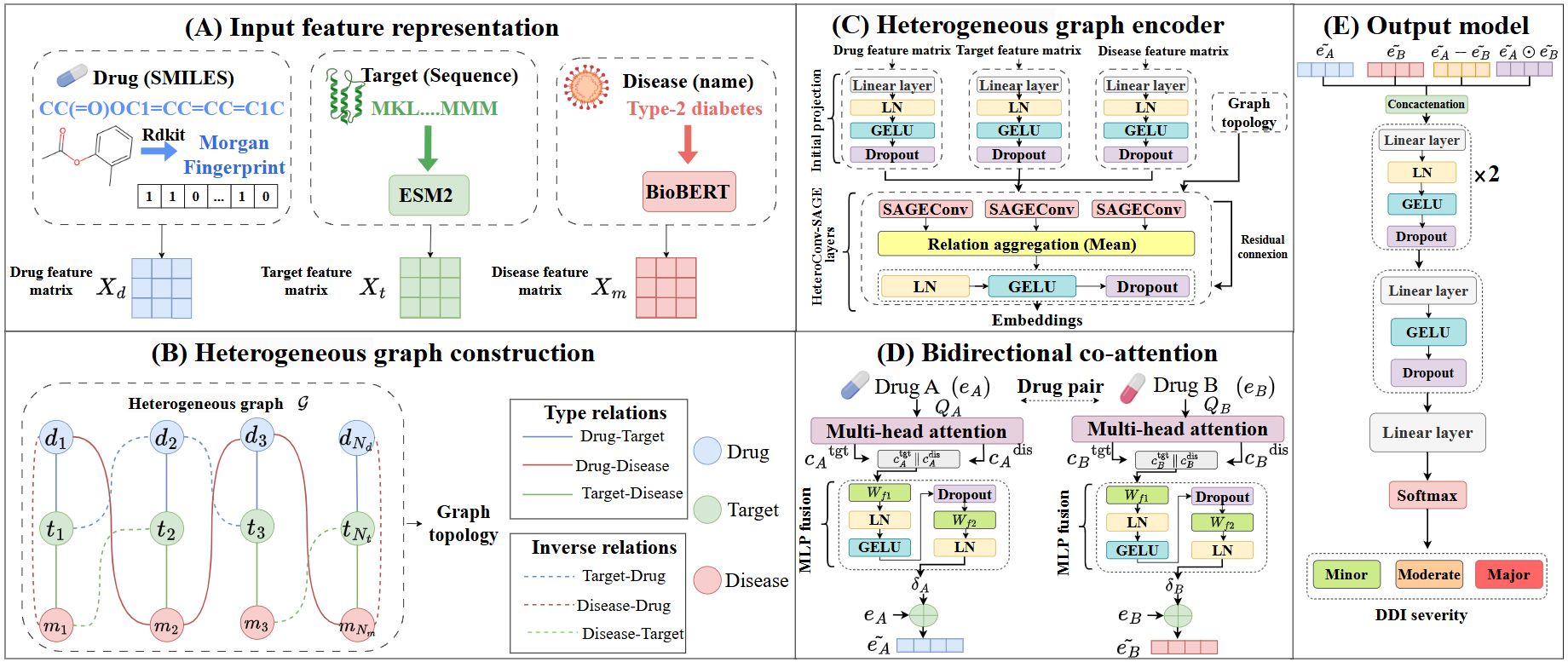}
    \caption{Model methodology}
    \label{fig:fig1}
\end{figure*}
}
\subsection{Input feature representation}
Below, we describe the feature representation:
\subsubsection{Drug}
Let $ \mathcal{D}= \{d_1, \ldots, d_{N_d}\}$ be the set of drugs. 
Each drug is represented by its SMILES string $d_i$.
We use the RDKit library to compute a Morgan Fingerprint,
exploring the molecular graph in a circular manner up to a radius of $r=2$, capturing local substructures around each atom.
This fingerprint is noted for its ability to represent local chemical patterns associated with biological activity.
Each molecule is encoded as a binary vector: $X_d \in \{0,1\}^{N_d \times 2048}$,where $2048$ is fingerprint size.
\subsubsection{Protein}
Let $ \mathcal{T}= \{t_1, \ldots, t_{N_t}\}$ be the set of protein targets.
Each protein target $t_j$ is represented by its amino acid sequence $\sigma_j$, which is truncated to $L_{\max}=1022$ residues.
We use the protein language model ESM-2~\cite{esm2}, which is pre-trained by masked language modeling on 250 million UniRef50 sequences. 
Its weights are frozen during training to avoid overfitting.
Each residue's representation is extracted at the last hidden layer:
$ H_j = \mathrm{ESM\text{-}2}(\sigma_j) \;\in\; \mathbb{R}^{L_j \times 320}$. Where: $320$ is the ESM-2 embedding dimension \cite{esm2}.
The protein embedding is obtained by mean-pooling over the residue positions, excluding special tokens:
$ x_{t_j} = \frac{1}{L_j}\sum_{k=1}^{L_j} H_j[k,:] \;\in\; \mathbb{R}^{320}$. The target feature matrix is: $X_t \in \mathbb{R}^{N_t \times 320}$.

We chose ESM-2 because it captures evolutionary long-range dependencies across millions of diverse protein sequences through the masked language modeling objective, significantly outperforming the previous generation model ESM-1b at a comparable number of parameters~\cite{esm2}.
\subsubsection{Disease}
Let $ \mathcal{M}= \{m_1, \ldots, m_{N_m}\}$ be the set of diseases.
Each disease $m_k$ is associated with a natural language name $q_k$. 
We encode the semantics of diseases using BioBERT~\cite{biobert}, a BERT model pre-trained on PubMed and PMC abstracts, whose weights are frozen.
Each name is tokenized and truncated to 64 tokens, which is sufficient to cover all the disease names in the dataset, whose maximum observed length is 18 tokens (95\textsuperscript{th} percentile: 13 tokens).
The disease embedding corresponds to the \textsc{[cls]} token representation at the last hidden layer:
$x_{m_k} = \mathrm{BioBERT}(q_k)_{\textsc{cls}} \;\in\; \mathbb{R}^{768}$. Where: $768$ is the hidden dimension of BERT-base~\cite{bert}.
The disease feature matrix is: $X_m \in \mathbb{R}^{N_m \times 768}$.
BioBERT is preferred over the generalist BERT because it has been specifically adapted to the biomedical domain, which allows it to better capture the semantics of clinical terminology and disease names~\cite{biobert}.
\subsection{Heterogeneous graph construction}
The heterogeneous graph is $\mathcal{G}=(\mathcal{V},\mathcal{E},\mathcal{R})$, with node set:
\begin{equation}
    \mathcal{V} = \mathcal{D} \cup \mathcal{T} \cup \mathcal{M},
    \qquad
    |\mathcal{V}| = N_d + N_t + N_m
    \label{eq:nodes}
\end{equation}
The edge set $\mathcal{E}$ is defined over six relation types (three directed and their inverses):
$r_1 : \mathcal{D} \rightarrow \mathcal{T}$, $r_2 : \mathcal{D} \rightarrow \mathcal{M}$, $r_3 : \mathcal{T} \rightarrow \mathcal{M}$

The inverse relations $r_1^{-1}, r_2^{-1}, r_3^{-1}$ enable bidirectional message passing. The full edge set is:
$\mathcal{E} = \bigcup_{r \in \mathcal{R}} \mathcal{E}_r, \qquad \mathcal{E}_r = \{(u,v) \mid u \xrightarrow{r} v\} $.

For each drug $d_i$, we define its direct target neighborhood
and its two-hop disease neighborhood:
$    \mathcal{T}(d_i) = \{t \in \mathcal{T} \mid
    (d_i, t) \in \mathcal{E}_{r_1}\}, \qquad
    \mathcal{M}(d_i) = \smash{\bigcup_{t \in \mathcal{T}(d_i)}}
    \mathcal{M}(t)
    \label{eq:neighborhoods}
$
\subsection{Heterogeneous graph encoder}
\subsubsection{Initial projection} 
Each node type is mapped to a common latent space
of dimension $H=256$ via a linear layer followed by
layer normalization (LN), a
GELU, and a dropout \cite{fleuret2023little}:
\begin{equation}
    h_v^{(0)}
    = \mathrm{Dropout}\!\Bigl(\mathrm{GELU}\bigl(
        \mathrm{LN}(W_{\tau(v)}\,x_v + b_{\tau(v)})\bigr)\Bigr)
    \label{eq:proj}
\end{equation}
Where: $x_v \in \{X_d, X_t, X_m\}$ is the feature vector of node $v$ of type $\tau(v) \in \{\mathcal{D}, \mathcal{T}, \mathcal{M}\}$.
With: $W_d \in \mathbb{R}^{256\times 2048}$,
$W_t \in \mathbb{R}^{256\times 320}$,
$W_m \in \mathbb{R}^{256\times 768}$.
\subsubsection{HeteroConv-SAGE layers}
Then, we employ three successive HeteroConv layers \cite{pyg}. 
At each layer $\ell \in \{1, 2, 3\}$, for a node $v$ and each incident relation $r \in \mathcal{R}_v$, the relation-specific representation $\tilde{h}_{v,r}^{(\ell)}$ is computed using a GraphSAGE operator \cite{sage}:
$
    \tilde{h}_{v,r}^{(\ell)}
    = W_{1,r}^{(\ell)} h_v^{(\ell-1)}
    + W_{2,r}^{(\ell)} \cdot \frac{1}{|\mathcal{N}_r(v)|}
    \sum_{u \in \mathcal{N}_r(v)} h_u^{(\ell-1)}
    \label{eq:sage}
$. 

These relation-specific messages are aggregated by computing their mean $\tilde{h}_v^{(\ell)} = \frac{1}{|\mathcal{R}_v|} \sum_{r \in \mathcal{R}_v} \tilde{h}_{v,r}^{(\ell)}$. 
The resulting representation is then processed through a residual block comprising LN, GELU, and dropout \cite{fleuret2023little}:
\begin{equation}
    h_v^{(\ell)}
    = \mathrm{Dropout}\left(\mathrm{GELU}\left(
        \mathrm{LN}\left(\tilde{h}_v^{(\ell)}\right)
    \right)\right) + h_v^{(\ell-1)}
    \label{eq:heteroconv}
\end{equation}

The final embeddings for drugs, targets, and diseases are:
$    e_{d_i} = h_{d_i}^{(3)}, \quad
    e_{t_j} = h_{t_j}^{(3)}, \quad
    e_{m_k} = h_{m_k}^{(3)}
    \;\in\; \mathbb{R}^{256}
    \label{eq:final_emb}
$.

Three successive GraphSAGE layers enables the propagation of information over multiple hops, thereby covering drug-target-disease interactions across the heterogeneous graph.
\subsection{Bidirectional co-attention module}
For a pair $(d_A, d_B)$, let $e_A, e_B $ be their embeddings obtained from the heterogeneous encoder.
each drug interrogates the other's targets via a multi-head attention \cite{attention}.
\begin{equation}
    Q_A = W_Q\,\mathrm{LN}(e_A), \quad
    K_B = W_K\,\mathrm{LN}(T_B), \quad
    V_B = W_V\,\mathrm{LN}(T_B)
    \label{eq:QKV}
\end{equation}
Where $T_B \in \mathbb{R}^{K_t \times 256}$ is the matrix of 
encoder embeddings of the 
$K_t$ targets of $d_B$, and $M_B \in \{0,-\infty\}^{K_t}$ masks the targets absent from $d_B$.
The attention weights are:
\begin{equation}
    \alpha_{A \to B}
    = \mathrm{softmax}\!\left(
        \frac{Q_A\,K_B^\top}{\sqrt{d_k}} + M_B
    \right)
    \;\in\; \mathbb{R}^{K_t}
    \label{eq:attn}
\end{equation}

The target context vector is: $c_A^{\mathrm{tgt}} = W_O\,\mathrm{MultiHead}(Q_A, K_B, V_B)$.
The disease context is the weighted sum, by $\bar{\alpha}_{A\to B}$, 
of the average disease embeddings associated with the targets of $d_B$:
$
    c_A^{\mathrm{dis}}
    = \sum_{j=1}^{K_t} \bar{\alpha}_{A\to B}[j]\;
    W_{\mathrm{dis}}\,\mu_j, \;
    \mu_j = \frac{1}{|\mathcal{M}(t_j)|}
    \sum_{m \in \mathcal{M}(t_j)} x_m
    \label{eq:ctx_dis}
$. Where $W_{\mathrm{dis}} \in \mathbb{R}^{256 \times 768}$ projects the BioBERT embeddings into the encoder space.
The contexts $c_A^{\mathrm{tgt}}$ and $c_A^{\mathrm{dis}}$ are fused by a two-layer MLP with
LN, GELU, dropout (Drop) \cite{fleuret2023little}:
\begin{equation}
    \delta_A
    = \mathrm{LN}\!\Bigl(W_{f2}\,\mathrm{Drop}\bigl(
        \mathrm{GELU}\bigl(\mathrm{LN}(
        W_{f1}[c_A^{\mathrm{tgt}} \,\|\, c_A^{\mathrm{dis}}]
        )\bigr)\bigr)\Bigr)
    \label{eq:fusion}
\end{equation}
\begin{equation}
    \tilde{e}_A = e_A + \delta_A
    \label{eq:residual}
\end{equation}

The same operation is applied symmetrically to $d_B$.

The final vector concatenates four terms:
$    p = \bigl[\tilde{e}_A \;\|\; \tilde{e}_B \;\|\;
            (\tilde{e}_A - \tilde{e}_B) \;\|\;
            (\tilde{e}_A \odot \tilde{e}_B)\bigr]
    \in \mathbb{R}^{1024}
$. Where: $\odot$ denotes the Hadamard product.
This module is motivated by the fact that many DDI result from a protein target shared by a pair of drugs~\cite{wilson2022network}. 
The model captures mutual pharmacological dependencies between drug pairs by integrating protein targets and associated diseases.
\subsection{Output model}
The pair vector $p$ is fed into a classifier with three hidden layers, followed by a final output layer:
\begin{align}
    p^{(1)} &= \mathrm{Dropout}\bigl(\mathrm{GELU}(\mathrm{LN}(W^{(1)}p+b^{(1)}))\bigr)
            \\
    p^{(2)} &= \mathrm{Dropout}\bigl(\mathrm{GELU}(\mathrm{LN}(W^{(2)}p^{(1)}+b^{(2)}))\bigr)
            \\
    p^{(3)} &= \mathrm{Dropout}\bigl(\mathrm{GELU}(W^{(3)}p^{(2)}+b^{(3)})\bigr)
            \\
    z       &= W^{(4)}p^{(3)}+b^{(4)}
            \;\in\; \mathbb{R}^{N_c}
\end{align}

Where: $N_c=3$ is the number of DDI severity classes.

The final prediction is:
$\hat{y} = \mathrm{softmax}(z) \;\in\; \mathbb{R}^{N_c}$

In this study, we used the cross-entropy (CE) loss function:
$
    \mathcal{L} = -\frac{1}{N}\sum_{i=1}^{N}\sum_{k=1}^{N_c}
    y_{i,k}\,\log\hat{y}_{i,k}
$
\section{Experimental results and discussion}\label{result}
This section presents the dataset, training strategy, evaluation metrics, and results.
\subsection{Dataset collection and preprocessing}
In this study, we constructed a dataset from several public databases to represent a rich set of heterogeneous interactions. 
DrugBank \cite{data1} (version 5.1.18), DDinter \cite{data2}, TTD \cite{data3}, and UniProt \cite{data4} were selected due to their broad coverage of biomedical interactions. 
DDInter was applied to extract DDI and their associated severity classes, while DrugBank was exploited to obtain SMILES  representations. 
TTD provides information on DTI, as well as drug-disease and target-disease associations. UniProt complements this data with the protein sequences of the targets.
However, no single database covers all the relationships necessary for the complete modeling of a heterogeneous biomedical network (see Table \ref{tab:dataset_summary}).
The DDI interactions are divided into three severity classes: minor (4.88\%), moderate (72.53\%), and major (22.59\%).
\begin{table}[H]
    \vspace{-5pt}
\caption{Dataset summary}
\label{tab:dataset_summary}
\centering
    \vspace{-5pt}
\begin{tabular}{l r}
\hline
\textbf{Entity / Interaction} & \textbf{Number of Instances} \\
\hline
Drug & 1,126 \\
Target & 598\\
Disease & 539 \\
Drug--Drug Interaction & 64,948 \\
Drug--Target Interaction & 6,439 \\
Drug--Disease Association & 1,739 \\
Target--Disease Association & 4,754 \\
\hline
\vspace{-15pt}
\end{tabular}
\end{table}
\subsection{Training strategy and metrics employed}
In this study, the training strategy is as follows: a fixed test set (10\%) is set aside and used only for final evaluation. 
The remaining 90\% is subjected to five-fold cross-validation (CV), where each fold performs a stratified split of approximately 80/10 (training/validation).
A grid search is employed to determine optimal hyperparameters, with a learning rate explored in \{0.0001; 0.001; 0.01\}, a dropout rate in \{0.3; 0.4; 0.5\}, and a batch size in \{64; 128; 256\}, with the selected values being 0.0001, 0.3, and 256, respectively. 
We train the model over 90 epochs with the AdamW optimizer, 4 attention heads, a weight decay of 1e-2, and a ReduceLROnPlateau scheduler.

This study used macro F1-score, macro recall, and macro precision, defined as unweighted class-wise F1-score, recall, and precision averages.
To address class imbalance, we apply inverse frequency weighting (IFW). For each class $c$, a raw weight $\tilde{w}_c = 1/(n_c + \epsilon)$ is computed from the number of samples $n_c$, then normalized such that $w_c = \tilde{w}_c / \sum_{c'} \tilde{w}_{c'} \times C$. 
These weights are incorporated into CE loss.
\subsection{Results and discussion}
\subsubsection{Performance}
\begin{figure}[!htp]
    \centering
    \vspace{-6pt}
    \hspace*{-0.74cm} 
    \captionsetup{belowskip=-2pt}  
    \scalebox{1.03}{ 
        \begin{tabular}{cc} 
            \begin{subfigure}[b]{0.24\textwidth}
                \centering
                \includegraphics[width=\textwidth]{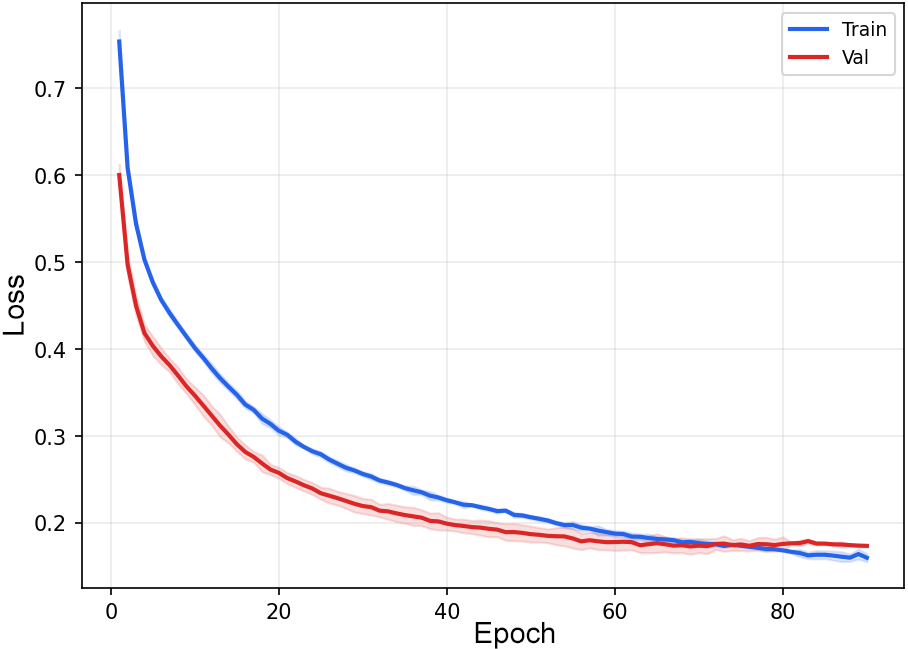}
                \caption{Without IFW}
                \label{fig:a}
            \end{subfigure} &
            \begin{subfigure}[b]{0.24\textwidth}
                \centering
                \includegraphics[height=3.1cm,width=\textwidth]{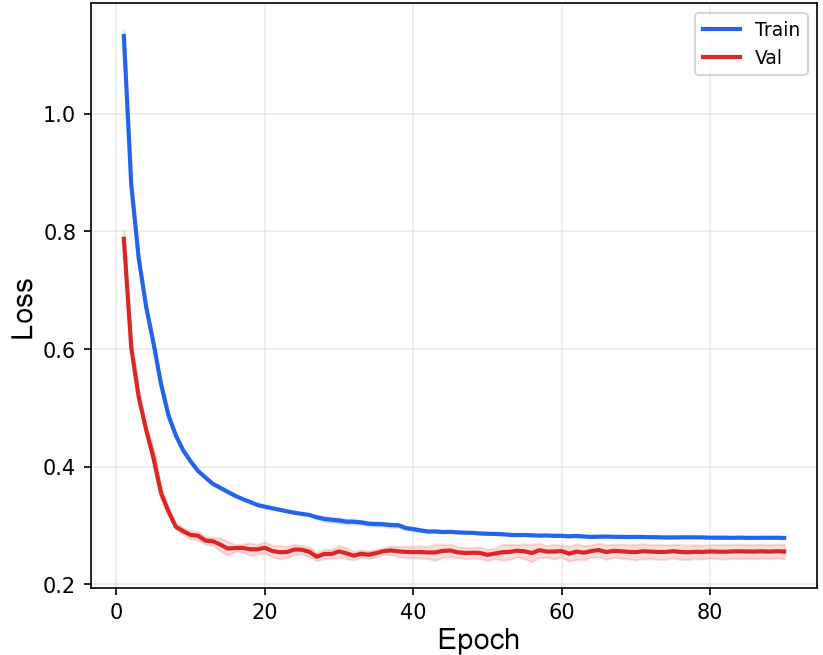}
                \caption{With IFW}
                \label{fig:b}
            \end{subfigure}
        \end{tabular}
    }
    \vspace{-9pt}
    \caption{Learning curves}
    \label{fig:LR}
\end{figure}

The results per class (see Table \ref{tab:classe}) indicate that the IFW strategy enhances the detection of the Minor class, with a recall gain of 0.753 to 0.863 and an F1-score gain of 0.803 to 0.875. 
Without weighting, this model performs worse across all classes, with the most pronounced difference observed in the Minor class, a typical behavior when classes are imbalanced. 
This improvement is observed in the Moderate and Major classes, indicating that IFW benefits the model while disproportionately correcting the bias toward the minority class.
The precision of the Minor class rises with IFW (0.887 vs 0.861 without weighting), 
IFW does not compromise the precision-recall balance for this class.
\begin{table}[H]
    \caption{Results per class}
    \vspace{-5pt}
    \label{tab:classe}
    \centering
    \renewcommand{\arraystretch}{1.1}
    \begin{tabular}{@{\hskip 0.2cm}c@{\hskip 0.2cm}c@{\hskip 0.2cm}c@{\hskip 0.2cm}c@{\hskip 0.2cm}c@{\hskip 0.1cm}}
    \hline
    \textbf{Class} & \textbf{Strategy}  & \textbf{F1. (std)} & \textbf{Rec. (std)} & \textbf{Prec. (std)} \\
    \hline
    \multirow{2}{*}{Minor}
            & w/ IFW &  0.875±0.008 & 0.863±0.013 & 0.887±0.021 \\
            & w/o IFW & 0.803±0.003 & 0.753±0.007 &  0.861±0.009\\\hline
    \multirow{2}{*}{Moderate}
            & w/ IFW  & 0.975±0.001 & 0.974±0.001 &  0.976±0.001\\
            & w/o IFW & 0.962±0.001 & 0.969±0.001 &  0.956±0.002\\\hline
    \multirow{2}{*}{Major}
            & w/ IFW & 0.945±0.002 & 0.951±0.001 & 0.939±0.004\\
            & w/o IFW & 0.912±0.001 & 0.905±0.006 & 0.920±0.004 \\
    \hline
    \end{tabular}
\end{table}
The five-fold CV (see Table \ref{tab:cv}) shows good model stability with IFW: the standard deviations remain low across all macro metrics (F1: 0.932±0.003, recall: 0.929±0.004, precision: 0.934±0.007), with a maximum variation of less than 2 percentage points between folds. 
\begin{table}[H]
    \caption{Five-fold CV results (with IFW)}
    \label{tab:cv}
    \centering
    \renewcommand{\arraystretch}{1.05} 
    \begin{tabular}{@{\hskip 0.2cm}c@{\hskip 0.2cm}c@{\hskip 0.2cm}c@{\hskip 0.2cm}c@{\hskip 0.1cm}}
    \hline
    \textbf{K\_fold} & \textbf{Macro F1. (std)} & \textbf{Macro Rec. (std)} & \textbf{Macro Prec. (std)}\\
    \hline
    1 & 0.926 & 0.924 & 0.929\\
    2 & 0.937 & 0.927 & 0.947\\
    3 & 0.932 & 0.927 & 0.936\\
    4 & 0.932 & 0.932 & 0.931\\
    5 & 0.932 & 0.935 & 0.928\\
    Avg &  0.932$\pm$0.003 & 0.929$\pm$0.004  &  0.934$\pm$0.007   \\
    \hline
    \end{tabular}
    \vspace{-6pt}
\end{table}
As shown in Figure \ref{fig:LR}, we observe that without IFW, convergence is gradual, with overfitting appearing around epoch 60, and the validation loss exceeding the training loss toward the later epochs.
With IFW, the initial loss is higher, but convergence is faster and stable, with no signs of overfitting.

\begin{figure}[!htb]
    \centering
    \hspace*{-0.75cm} 
    \scalebox{1}{ 
        \begin{tabular}{cc} 
            \begin{subfigure}[b]{0.24\textwidth}
                \centering
                \includegraphics[width=\textwidth]{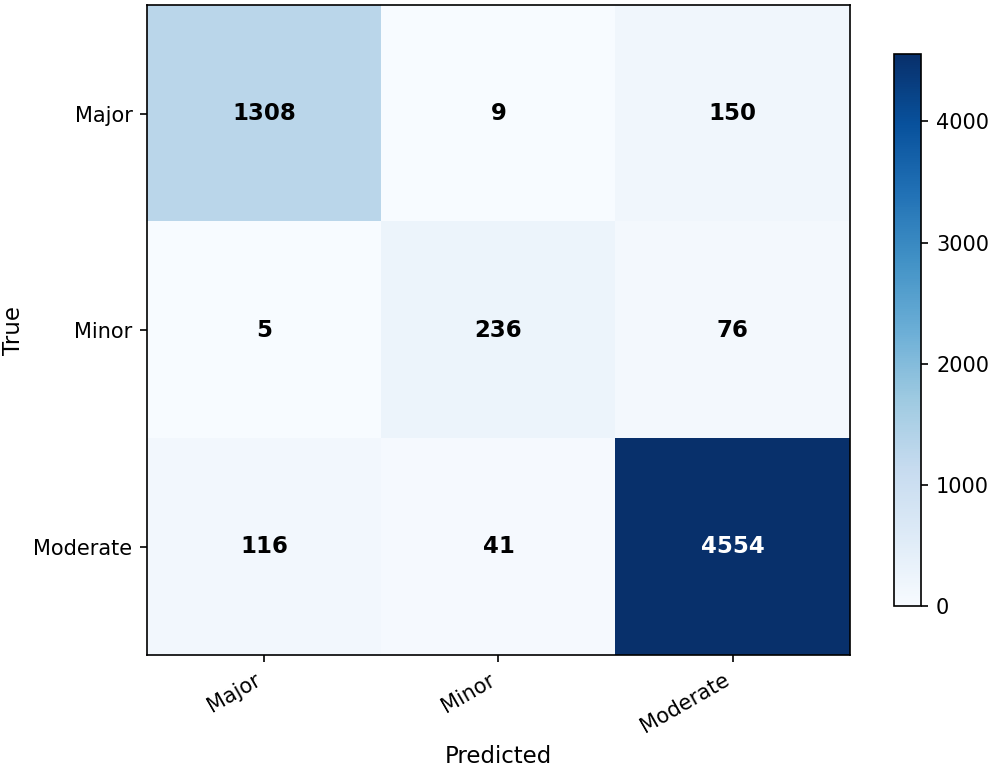}
                \caption{Without IFW}
                \label{fig:No_IF_MF}
            \end{subfigure} &
            \begin{subfigure}[b]{0.24\textwidth}
                \centering
                \includegraphics[width=\textwidth]{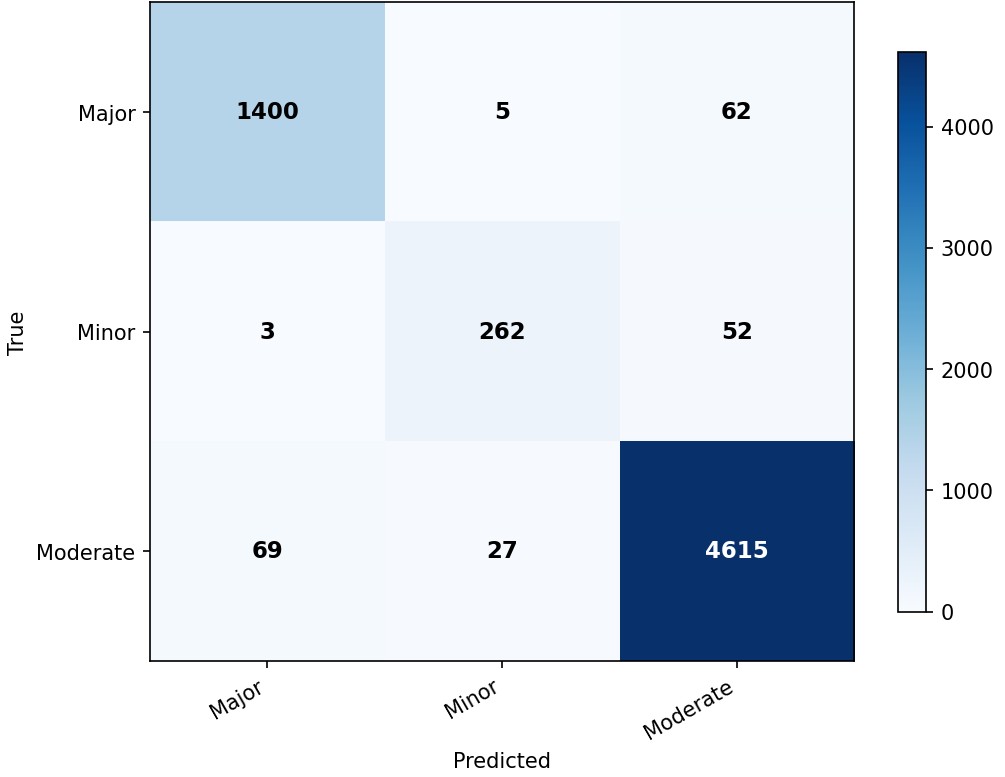}
                \caption{With IFW}
                \label{fig:IF_MF}
            \end{subfigure}
        \end{tabular}
    }
    \vspace{-10pt}
    \caption{Confusion matrix}
    \label{fig:MF}
    \vspace{-20pt}
\end{figure}

Figure \ref{fig:MF} illustrates the confusion matrix for the test set. We observe that with IFW, the Minor class increases from 236 to 262 correct predictions, Major from 1,308 to 1,400, and Moderate from 4,554 to 4,615. This gain across all three classes simultaneously demonstrates that IFW corrects the imbalance without penalizing the majority class.
\subsubsection{Comparison results}
In the following, we compare HeteroDDI to four classical baselines (Random Forest (RF), XGBoost, LightGBM, and MLP) using only the concatenation of the Morgan fingerprints of the two drugs, with the same five-fold protocol and IFW.
Table \ref{tab:ComparaisonML} shows that HeteroDDI surpasses all baselines.
RF and LightGBM remain limited (macro F1 $\preceq$ 0.646), and XGBoost exhibits a low macro recall (0.550), revealing a bias toward the largest classes. 
MLP is the most competitive with a macro F1 of 0.870, but it still falls short of HeteroDDI (0.932).
\begin{table}[H]
    \caption{Baseline ML results (with IFW)}
    \label{tab:ComparaisonML}
    \centering
    \renewcommand{\arraystretch}{1.05} 
    \begin{tabular}{@{\hskip 0.2cm}c@{\hskip 0.2cm}c@{\hskip 0.2cm}c@{\hskip 0.2cm}c@{\hskip 0.1cm}}
    \hline
    \textbf{Model} & \textbf{Macro F1. (std)} & \textbf{Macro Rec. (std)} & \textbf{Macro Prec. (std)}\\   
    \hline
    RF & 0.644±0.006 & 0.708±0.008 & 0.612±0.004\\
    XGBoost & 0.612±0.014 & 0.550±0.012 & 0.835±0.007\\
    LightGBM  &  0.646±0.005 & 0.765±0.005 & 0.608±0.004\\
    MLP & 0.870±0.009 & 0.852±0.011 & 0.892±0.006\\
    HeteroDDI & \textbf{0.932±0.003} & \textbf{0.929±0.004} & \textbf{0.934±0.007}\\
    \hline
    \end{tabular}
    \vspace{-7pt}
\end{table}
In Table \ref{tab:Comparaison}, we compare HeteroDDI to two variants that use the same training protocol and the same IFW weighting, where only the graph encoder is substituted: GCN \cite{zhou2020graph} and GATv2 \cite{brody2021attentive} replace HeteroConv-SAGE, respectively. 
Our model outperforms both variants on all metrics, with a macro F1-score of 0.932±0.003 compared to 0.900±0.006 for GCN and 0.872±0.005 for GATv2. GCN exhibits good recall but lower precision, revealing a tendency toward false positives, while GATv2 achieves the lowest performance.
\begin{table}[H]
    \caption{Graph-based comparison results (with IFW)}
    \label{tab:Comparaison}
    \centering
    \renewcommand{\arraystretch}{1.05} 
    \begin{tabular}{@{\hskip 0.2cm}c@{\hskip 0.2cm}c@{\hskip 0.2cm}c@{\hskip 0.2cm}c@{\hskip 0.1cm}}
    \hline
    \textbf{Model} & \textbf{Macro F1.} & \textbf{Macro Rec.} & \textbf{Macro Prec.}\\   
    \hline
    GATv2 &  0.872±0.005 &  0.881±0.007 & 0.867±0.011\\
    GCN &  0.900±0.006 &  0.920±0.017 & 0.884±0.021\\
    HeteroDDI & \textbf{0.932±0.003} & \textbf{0.929±0.004} & \textbf{0.934±0.007}\\
    \hline
    \end{tabular}
    \vspace{-7pt}
\end{table}
\subsubsection{Ablation study}
In order to evaluate the impact of each component, we created six ablation variants.
In the w/o target nodes variant, the protein target nodes are removed from the graph, retaining only the direct drug–disease relationships.
In the w/o disease nodes variant, the disease nodes are removed, keeping only the drug–target relationships.
In the w/o ESM-2 variant, the protein embeddings are replaced by physicochemical descriptors calculated from the sequence, without any pre-trained model. 
In the w/o BioBERT variant, the disease node embeddings are replaced by one-hot encoding. 
In w/o Co-attention, this bidirectional module is disabled, and the pair vector is formed by concatenating the embeddings of two drugs.
Finally, in Unidirectional Co-attention, only the direction of co-attention changes: drug A queries B, without a symmetrical response.

As shown in Table~\ref{tab:Ablation}, each removal results in a systematic performance decline. 
The removal of target nodes produces the most pronounced drop (macro F1: 0.880), followed by disease nodes (0.890), suggesting the centrality of the heterogeneous graph.
The other components (ESM-2, BioBERT, and co-attention) result in moderate and comparable declines (macro F1: 0.904–0.908). Unidirectional co-attention (macro F1: 0.911) remains closest to the full model, indicating a single direction of querying captures the bulk of the signal, with bidirectional feedback providing a measurable refinement.
\begin{table}[H]
    \caption{Ablation study (with IFW)}
    \label{tab:Ablation}
    \centering
    \renewcommand{\arraystretch}{1.05} 
    \begin{tabular}{@{\hskip 0.2cm}c@{\hskip 0.2cm}c@{\hskip 0.2cm}c@{\hskip 0.2cm}c@{\hskip 0.2cm}c@{\hskip 0.1cm}}
    \hline
    \textbf{Model} & \textbf{Macro F1.} & \textbf{Macro Rec.} & \textbf{Macro Prec.}\\
    \hline
    w/o target nodes & 0.880±0.011 & 0.901±0.017 & 0.866±0.035 \\
    w/o disease nodes & 0.890±0.005 & 0.889±0.018 & 0.893±0.015 \\
    w/o ESM-2 & 0.908±0.006 & 0.903±0.009 & 0.914±0.014 \\
    w/o BioBERT & 0.906±0.008 & 0.922±0.006 & 0.893±0.018\\
    w/o Co-attention & 0.904±0.008 & 0.914±0.006 & 0.895±0.017\\
    Unidirectional Co-attention & 0.911±0.006 & 0.915±0.006 & 0.908±0.018 \\
    Full & \textbf{0.932±0.003} & \textbf{0.929±0.004} & \textbf{0.934±0.007}\\
    \hline
    \end{tabular}
\end{table}

\section{Conclusion}\label{conclusion}
In this study, we proposed HeteroDDI, a model that predicts drug-drug interaction severity based on a heterogeneous graph with three node types (drugs, protein targets, diseases) and six relationship types. The multimodal encoder combines Morgan fingerprints, ESM-2 embeddings, and BioBERT, propagated via HeteroConv-SAGE, while bidirectional co-attention considers the targets and the disease context of the partner. 
HeteroDDI achieves a macro F1 score of 0.932, outperforming GCN and GATv2. The ablation study suggests that the graph structure is the critical factor. 
A limitation of this work is that, despite inverse frequency weighting, the Minor class remains the most difficult to predict, reflecting the imbalance in the dataset. 
In the future, we plan to enrich the graph with other types of interactions and explore deeper rebalancing strategies.

\end{document}